\documentclass[journal]{IEEEtran}

\usepackage{makecell} % 提供 \Xhline 加粗横线
\usepackage[table]{xcolor}   % 开启表格用的颜色支持
\definecolor{lightgray}{gray}{0.9}
\definecolor{darkgray}{gray}{0.8}
\definecolor{groupblue}{RGB}{240,247,250}
\usepackage{amsmath,amsfonts}

\usepackage{algcompatible}
\usepackage{algorithm}
\usepackage{algpseudocode}
\usepackage{array}
\usepackage[caption=false,font=footnotesize,labelfont=rm,textfont=rm]{subfig}
\usepackage{textcomp}
\usepackage{stfloats}
\usepackage{url}
\usepackage{verbatim}
\usepackage{graphicx}
\usepackage{cite}
\usepackage{rotating}

\usepackage{setspace}
\usepackage{soul}
\usepackage{multirow}
\usepackage{booktabs}
\usepackage{bigstrut}
\usepackage{hyperref}
\usepackage{tabu}
\usepackage{utfsym}

\usepackage{fancyhdr}
\fancypagestyle{firstpage}{
    \fancyhf{}
    
    \fancyhead[C]{%
        \scriptsize
        \shortstack[c]{
        This work has been submitted to the IEEE for possible publication.\\
        Copyright may be transferred without notice, after which this version may no longer be accessible.
        }
    }
}

\begin{document}

\title{CRAFT-4D: An Evolution-Aware Benchmark for Rethinking What Makes Point Cloud Video Understanding Truly 4D}
 \author{Jingkun~Yan,
    Jiayi~Shen,
   Hongwei~Ge,
   Yuxin~Jiang,
   Yiming~Guo

  % \thanks{This work has been submitted to the IEEE for possible publication. Copyright may be transferred without notice, after which this version may no longer be accessible.}
  \thanks{This work was supported by the Yunnan Provincial Major Science and Technology Special Plan Projects (202602AD080005, 202602AE090060), the Liaoning Key Research and Development Program (2025080041-JH2/1028), the Dalian Science and Technology Innovation Fund (2025JJ12CG028), the Fundamental Research Funds for the Central Universities (DUT25YG235, YBNLTS2026036). (Corresponding author: Hongwei Ge.)}

 % \thanks{This work involved human participants and was approved by the University Committee on Human Research Protection of East China Normal University. All participants provided written informed consent.
 % }
  
  \thanks{Jingkun Yan and Hongwei Ge are with the School of Computer Science and Technology, Dalian University of Technology, Dalian 116024, China (e-mail: jkyan@mail.dlut.edu.cn; gehw@dlut.edu.cn).}
  \thanks{Jiayi Shen and Yuxin Jiang are with the School of Communication, East China Normal University, Shanghai 200241, China (e-mail: jyshen@comm.ecnu.edu.cn; 52292300008@stu.ecnu.edu.cn).}
  \thanks{Yiming Guo is with St Anne’s College, University of Oxford, Oxford OX2 6HS, U.K. (e-mail: sann8160@ox.ac.uk).}
  }

% The paper headers
% \markboth{IEEE TRANSACTIONS ON Multimedia, 2026}%
% {Shell \MakeLowercase{\textit{et al.}}: A Sample Article Using IEEEtran.cls for IEEE Journals}
\markboth{}{}

% ====================================================================
\maketitle
\thispagestyle{firstpage}

% === ABSTRACT ====================================================================
% =================================================================================
\begin{abstract}
Point cloud videos promise to move 3D perception from static shape analysis to dynamic world understanding, making self-supervised learning essential for exploiting unlabeled 4D observations without costly annotations. Yet existing 4D point cloud datasets, ranging from reconstructed RGB-D action datasets to human-object interaction benchmarks, often define action categories based on coarse semantics or distinctive poses, allowing models to perform well without explicitly modeling how actions evolve over time. Recent self-supervised methods have explored contrastive learning and masked reconstruction, but their deterministic objectives are limited in modeling multiple plausible action evolutions and tightly coupled local-to-global motion structures. To expose and address these issues, we propose CRAFT-4D, an evolution-aware benchmark that deliberately tests temporal chirality, phase-order sensitivity, subtle local geometry, and evolving human-object relationships. We further present M2M-Diff4D, a diffusion pretraining framework with micro-to-macro guidance for evolution-aware 4D representation learning. During denoising, micro residual guidance preserves local geometric structure and motion continuity through geometry-aware and motion-consistent neighbors. Macro residual guidance clusters tokens into semantic-structural slots that attract related action parts, while a Roche-style separation constraint preserves margins between incoherent slots. Experiments show that CRAFT-4D reveals a hidden gap in current models between coarse semantic recognition and evolution-aware discrimination, while extensive evaluations across diverse benchmarks demonstrate the superior performance of M2M-Diff4D. Collectively, CRAFT-4D and M2M-Diff4D establish a more diagnostic benchmark and a generative pretraining paradigm for truly 4D point cloud understanding.
\end{abstract}

% === KEYWORDS ====================================================================
% =================================================================================

% === I. INTRODUCTION =============================================================
% =================================================================================
\section{Introduction}

\IEEEPARstart{P}{oint} cloud videos provide a promising means for intelligent systems to understand the dynamic real world \cite{paper_intro_survey, paper_tmm_intro2}. They have attracted increasing attention in autonomous driving \cite{paper_autonomous_driving, paper_intro_sam4d, paper_tmm_intro3}, embodied intelligence \cite{paper_embodied_intelligence, paper_tmm_embody}, and robotics \cite{paper_intro_robotics, paper_intro_lift3d}. Despite substantial progress, supervised 4D point cloud methods still rely heavily on large-scale manual annotations, limiting their practical use \cite{paper_FACL}. Self-supervised learning (SSL) therefore provides a promising way to learn transferable representations from unlabeled data \cite{paper_tip_ssl, paper_tmm_ssl}. However, the effectiveness of 4D SSL is difficult to establish if existing datasets do not require models to discriminate temporal evolution beyond static 3D geometry. When action categories can be recognized from a few key poses or coarse global semantics, strong downstream performance may not indicate that the learned representations capture genuinely dynamic 4D information. This raises a fundamental question: what makes point cloud video understanding truly 4D?

\begin{figure*}[t]
\centering
\includegraphics[width=0.84\textwidth]{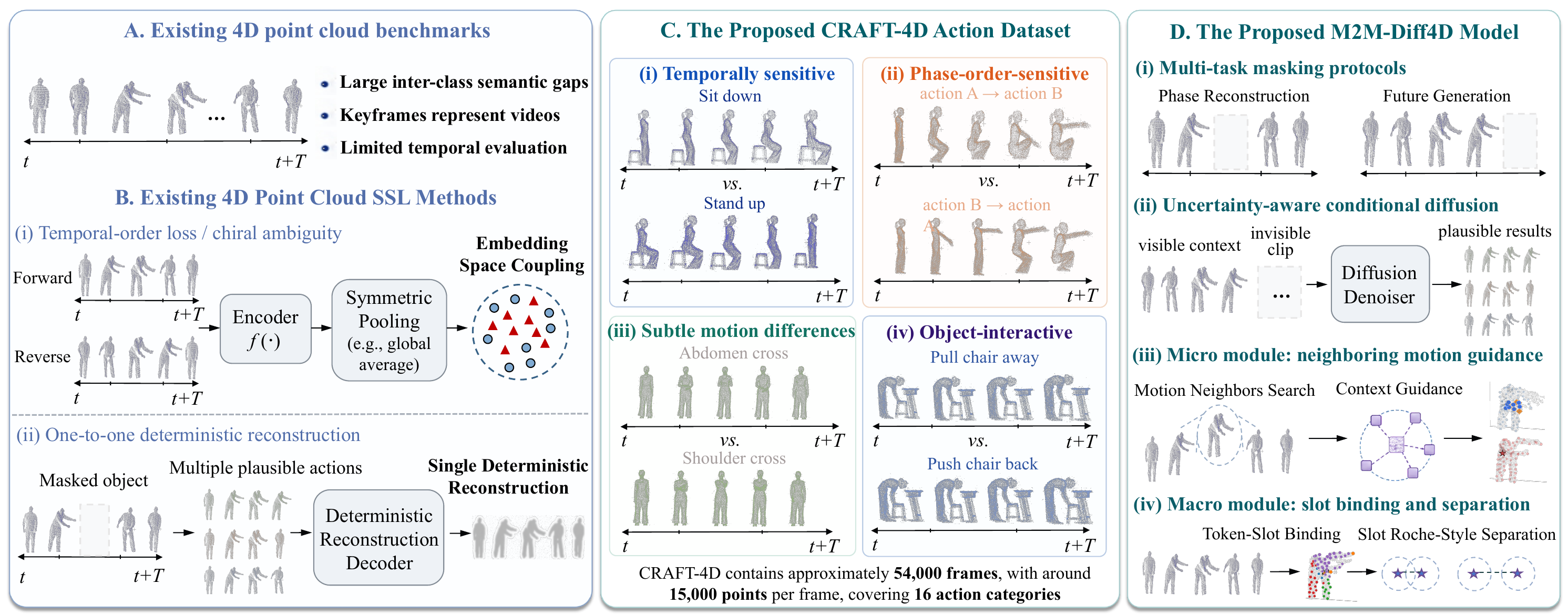}
\caption{Motivation and overview of CRAFT-4D and M2M-Diff4D. Existing benchmarks make 4D action recognition deceptively easy, as large semantic gaps and keyframes allow models to identify actions without resolving temporal evolution. Current 4D SSL methods further reduce temporal evolution to order-insensitive or deterministic targets. CRAFT-4D makes action evolution the evaluation target, while M2M-Diff4D models it through micro-to-macro guided conditional diffusion.}
\label{fig:introduction}
\end{figure*}

Early RGB-D action datasets were converted into point cloud videos through depth-based reconstruction \cite{paper_msr, paper_ntu_60}, but mainly emphasized dataset scale and category coverage. More recent benchmarks have extended 4D understanding to human-object interaction and LLM-based question answering \cite{paper_hoi4d, paper_ACTIVE, paper_EgoDynamic4D}. In parallel, 4D SSL methods have emerged to learn spatio-temporal representations through semantic contrastive learning and masked reconstruction \cite{paper_pointcmp, paper_m2psc}. Despite these advances, two limitations remain. First, current benchmarks inadequately evaluate action evolution, as clear inter-class differences and distinctive key poses may allow models to achieve strong performance without modeling temporal dynamics \cite{paper_chiral}. Second, most existing 4D SSL methods rely on deterministic pretraining objectives, limiting their ability to capture multiple plausible action evolutions. Consequently, current methods remain insufficient for learning effective 4D representations under temporal ambiguity and geometric coupling.

We propose CRAFT-4D, an evolution-aware benchmark designed to evaluate truly 4D point cloud video understanding, as shown in Fig. \ref{fig:introduction}. Unlike existing datasets, CRAFT-4D shifts the evaluation focus from key-pose recognition to temporal evolution. It is designed around four challenges: (1) temporal chirality, where reversing the temporal direction changes action semantics; (2) phase order, where the same action elements define different categories according to their temporal arrangement; (3) subtle local geometry, where actions differ only in small body-part configurations; and (4) evolving human-object relations, where action semantics depend on dynamic interaction trajectories.

We further present M2M-Diff4D, a latent diffusion pretraining framework with micro-to-macro guidance. During denoising, micro residual guidance preserves local geometric structure and motion continuity through geometry-aware and motion-consistent neighbors, while macro residual guidance captures global structural relations among action components through gravitational slot aggregation and Roche-style separation constraints.

Our main contributions are summarized as follows:
\begin{enumerate}
    \item We propose CRAFT-4D, an evolution-aware benchmark for truly 4D point cloud action understanding, designed to evaluate temporal chirality, phase-order sensitivity, subtle local geometry, and evolving human-object relationships.

    \item We present M2M-Diff4D, a diffusion pretraining framework with micro-to-macro guidance that models the conditional distribution of action evolution while preserving local motion patterns and global structural relationships during denoising.

    \item Experiments demonstrate that CRAFT-4D exposes challenge-specific representational limitations in current 4D models, while extensive evaluations across diverse benchmarks consistently validate the effectiveness of M2M-Diff4D.
\end{enumerate}

\section{Related Work}

\subsection{4D Point Cloud Benchmarks}
Benchmark design shapes both the spatio-temporal capabilities learned by 4D point cloud models and how they are evaluated. Early depth-based action datasets, including MSRAction-3D \cite{paper_msr} and NTU RGB+D 60/120 \cite{paper_ntu_60, paper_ntu_120}, established evaluation protocols centered on action categories, subject variation, and cross-view generalization. However, their categories are often distinguished by clear semantics or distinctive action patterns. Gesture datasets such as NvGesture \cite{paper_nvge} and SHREC’17 \cite{paper_shrec} introduce fine-grained hand dynamics but mainly focus on local gestures rather than full-body action evolution. More recent benchmarks have extended 4D understanding to large-scale human-object interaction and LLM-based question answering, as exemplified by HOI4D \cite{paper_hoi4d} and EgoDynamic4D \cite{paper_EgoDynamic4D}. However, these benchmarks are not explicitly designed to evaluate genuine temporal evolution. In contrast, CRAFT-4D targets such evolution through carefully designed action pairs, providing a dedicated benchmark for truly dynamic 4D representation learning.

\subsection{Self-supervised Learning for 4D Point Clouds}
Self-supervised learning provides a promising approach to learning representations from unlabeled point cloud videos. Early contrastive methods, including PointCPSC \cite{paper_pointcpsc} and CPR \cite{paper_CPR}, capture global temporal dynamics through clip ordering or future prediction but largely overlook explicit spatial geometry. Following the masked autoencoder (MAE) paradigm \cite{paper_mae}, MaST-Pre \cite{paper_mastpre}, PointCMP \cite{paper_pointcmp}, M2PSC \cite{paper_m2psc}, and 4DMAP \cite{paper_4dmap_pointnet4d} learn spatio-temporal context through masked reconstruction or autoregressive prediction. However, these methods may expose masked locations through ground-truth centers and rely on deterministic targets that collapse plausible motion evolutions into a single prediction. DiMP \cite{paper_dimp} introduces diffusion-based position reconstruction and motion modeling but lacks explicit local-to-global structural modeling. In contrast, M2M-Diff4D performs conditional latent diffusion with micro-to-macro residual guidance to preserve local motion patterns and global structural relations.

\begin{figure*}[htbp]
\centering
\includegraphics[width=0.85\textwidth]{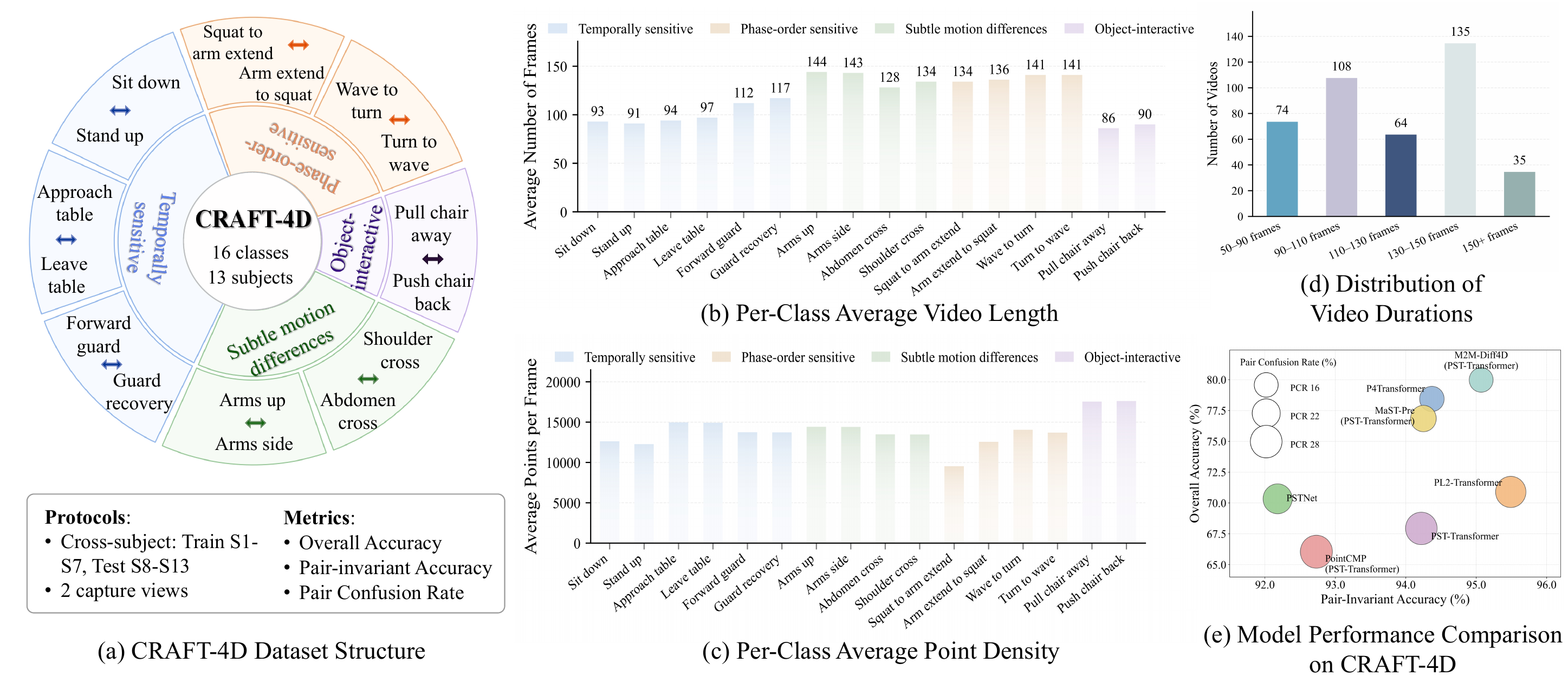} % Reduce the figure size so that it is slightly narrower than the column. Don't use precise values for figure width.This setup will avoid overfull boxes.
\caption{Overview of the CRAFT-4D benchmark. (a) shows the evolution-aware class organization, protocols, and evaluation metrics. (b)–(d) summarize dataset statistics, including video length, point density, and duration distribution. (e) compares representative models on CRAFT-4D.}
\label{fig:benchmark illustracttion}
\end{figure*}

\section{CRAFT-4D Benchmark}
We first explain why existing point cloud video benchmarks are insufficient for truly dynamic 4D understanding. We then present the evolution-aware action-pair design, dataset statistics, evaluation protocols, and metrics of CRAFT-4D.

\subsection{Benchmark Motivation}
Current 4D point cloud action benchmarks typically contain categories separated by clear semantic or motion differences. However, many real-world actions share similar static poses and differ mainly in temporal direction, phase order, or subtle local geometry. For example, sitting down and standing up evolve in opposite directions, waving before turning and turning before waving differ only in phase order, and crossing the arms over the abdomen or shoulders differs only in local body configuration. These cases expose the limitations of both current benchmarks, which may not require evolution-aware discrimination, and deterministic 4D SSL objectives, which are poorly suited to modeling temporal ambiguity and structural coupling. CRAFT-4D is therefore designed as a diagnostic benchmark rather than a scale-oriented general-purpose action dataset. Although it contains slightly fewer videos than MSRAction-3D \cite{paper_msr}, its longer sequences and dense multi-view reconstructions provide richer temporal and geometric observations for fine-grained evaluation of 4D action evolution.

\subsection{Evolution-aware Action Pair Design}
Unlike existing datasets that prioritize category coverage or scale, CRAFT-4D organizes easily confused action pairs into four evolution-aware challenges: temporal chirality, phase-order sensitivity, subtle local geometry, and evolving human-object relations. These challenges evaluate whether models can move beyond coarse semantic recognition to capture temporal direction, phase progression, localized structural changes, and dynamic interaction trajectories. Fig. \ref{fig:benchmark illustracttion} further summarizes the specific action categories, dataset statistics, and representative model performance on CRAFT-4D.

\subsection{Statistics, Protocols, and Metrics}
CRAFT-4D is acquired using an 84-camera multi-view reconstruction system. Each action is performed by 13 subjects and recorded from two opposite viewpoints at $0^\circ$ and $180^\circ$. Following a standardized preprocessing pipeline, the dataset comprises 416 point cloud videos, with approximately 130 frames per video and 15,000 points per frame on average, yielding more than 54,000 frames and 800 million points in total. Given its emphasis on fine-grained temporal evolution, CRAFT-4D adopts clip-level evaluation as the primary protocol. For the $i$-th test clip, let $y_i$ and $\hat{y}_i$ denote the ground-truth and predicted labels, respectively. We report overall accuracy (OA), pair-invariant accuracy (PIA), and pair confusion rate (PCR). The 16 classes are organized into eight evolution-aware action pairs, and we define $g(y)=\lfloor (y-1)/2 \rfloor+1$ as the pair index of label $y$. The three metrics are formulated as
\begin{equation}
\begin{aligned}
\mathrm{OA} &= \frac{1}{N}\sum_{i=1}^{N}\mathbb{I}(\hat{y}_i=y_i),\\
\mathrm{PIA} &= \frac{1}{N}\sum_{i=1}^{N}\mathbb{I}\big(g(\hat{y}_i)=g(y_i)\big),\\
\mathrm{PCR} &=
\frac{
\sum_{i=1}^{N}\mathbb{I}\big(g(\hat{y}_i)=g(y_i)\land \hat{y}_i\neq y_i\big)
}{
\sum_{i=1}^{N}\mathbb{I}\big(g(\hat{y}_i)=g(y_i)\big)+\epsilon
},
\end{aligned}
\end{equation}
where $N$ denotes the number of test clips, $\mathbb{I}(\cdot)$ is the indicator function, and $\epsilon$ is a small positive constant for numerical stability. PIA treats each action pair as a single semantic group and measures coarse-grained pair-level recognition, whereas PCR quantifies the proportion of intra-pair misclassifications among clips assigned to the correct action pair.

\section{METHOD}
We first present the overall architecture of M2M-Diff4D, comprising student--teacher encoders, multi-protocol masking, spatio-temporal center modeling, and latent diffusion with micro-to-macro guidance. We then elaborate on spatio-temporal center modeling and micro-to-macro residual guidance, followed by the overall training objective with coordinate refinement and semantic contrastive supervision.

\begin{figure*}[htbp]
\centering
\includegraphics[width=0.87\textwidth]{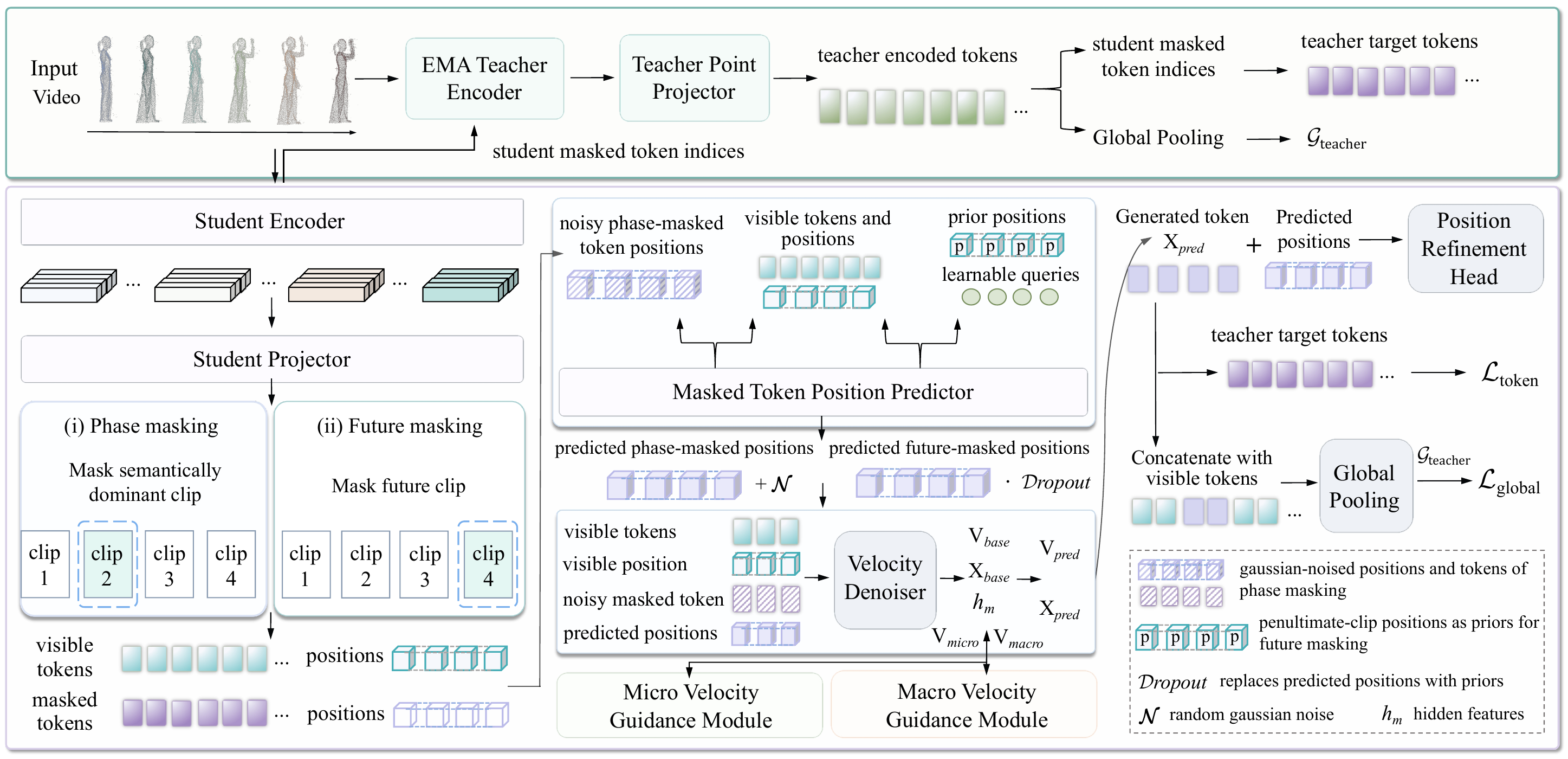} % Reduce the figure size so that it is slightly narrower than the column.
\caption{Overall architecture of M2M-Diff4D. The EMA teacher provides stable supervision, and the student branch performs phase/future masking, shortcut-resistant position prediction, and conditional latent denoising. During denoising, micro velocity guidance preserves motion-consistent local information, while macro velocity guidance models global structural relations.}
\label{fig:method}
\end{figure*}

\subsection{Overall Workflow}
We propose M2M-Diff4D (Fig. \ref{fig:method}), a latent diffusion pretraining framework designed to address temporal ambiguity and geometric coupling in truly 4D action understanding. It comprises four components: student--teacher encoders, multi-protocol masking, spatio-temporal center modeling, and latent diffusion with micro-to-macro guidance. Given a 4D point cloud sequence, the student encoder extracts spatio-temporal tokens and their positions, while the EMA teacher provides stable masked-token targets $\mathbf{Z}_{M}^{T}$ and a global semantic target $\mathcal{G}_{\mathrm{teacher}}$ \cite{paper_byol}. The masking module \cite{paper_mae} removes either the most semantically informative subclip or the final subclip, producing visible tokens and positions $(\mathbf{Z}_{V},\mathbf{P}_{V})$ and masked tokens and positions $(\mathbf{Z}_{M},\mathbf{P}_{M})$. To avoid positional leakage and shortcut learning from ground-truth masked centers, the center modeling module infers masked-token centers from the visible context. Conditioned on the visible context and predicted centers, the latent diffusion module reconstructs the masked targets, while micro and macro residual guidance preserve local motion patterns and global structural consistency during denoising, respectively.

\subsection{Spatio-temporal Center Modeling}
Following multi-protocol masking, we obtain the visible tokens and positions $(\mathbf{Z}_{V},\mathbf{P}_{V})$ and the masked tokens and positions $(\mathbf{Z}_{M},\mathbf{P}_{M})$. To reconstruct the masked targets, the latent diffusion decoder constructs masked queries, whose formation requires spatial centers that provide essential geometric information. However, directly using the ground-truth centers of masked tokens may reveal the missing locations without requiring inference from the visible context, thereby encouraging shortcut learning. Inspired by \cite{paper_dimp}, we perturb the masked centers with noise and recover them from the visible context.

For the phase-masking protocol, we first perturb the clean masked spatial centers with diffusion noise:
\begin{equation}
\mathbf{c}_{t}^{M}
=
\sqrt{\bar{\alpha}_{t}^{c}}\mathbf{c}_{0}^{M}
+
\sqrt{1-\bar{\alpha}_{t}^{c}}\boldsymbol{\epsilon}^{c},
\label{eq:center_diffusion}
\end{equation}
where $\mathbf{P}_{M}=[\mathbf{c}_{0}^{M},\boldsymbol{\tau}^{M}]$, with $\mathbf{c}_{0}^{M}$ and $\boldsymbol{\tau}^{M}$ denoting the spatial centers and temporal indices of the masked tokens, respectively. $\mathbf{c}_{t}^{M}$ represents the noisy centers, $\bar{\alpha}_{t}^{c}$ is the cumulative center-noise coefficient, and $\boldsymbol{\epsilon}^{c}\sim\mathcal{N}(0,\mathbf{I})$ denotes center-wise Gaussian noise. 

The noisy centers then query the visible tokens and centers through cross-attention, and an MLP predicts the masked centers:
\begin{equation}
\hat{\mathbf{c}}^{\mathrm{coarse}}
=\operatorname{MLP}(
\operatorname{CrossAttn}(\mathbf{c}_{t}^{M},\boldsymbol{\tau}^{M},\mathbf{Z}_{V},\mathbf{P}_{V})),
\label{eq:phase_center_attention}
\end{equation}
where $\mathbf{Z}_{V}$ and $\mathbf{P}_{V}$ are the visible tokens and positions, and $\hat{\mathbf{c}}^{\mathrm{coarse}}$ is the coarse center prediction.

For the future-masking protocol, weakly perturbed center positions may still leak future geometric information. We therefore employ learnable queries together with a spatial prior derived from the final visible subclip to predict future centers:
\begin{equation}
\hat{\mathbf{c}}^{\mathrm{coarse}}
=
\operatorname{MLP}(\operatorname{CrossAttn}(\mathbf{q}_{f},\boldsymbol{\tau}^{M},\mathbf{c}_{\mathrm{prior}},\mathbf{Z}_{V},\mathbf{P}_{V})),
\label{eq:future_center_attention}
\end{equation}
where $\mathbf{q}_{f}$ denotes the learnable queries, and $\mathbf{c}_{\mathrm{prior}}$ represents the spatial prior.

Before latent diffusion decoding, we further apply mild noise perturbation to the predicted phase centers and stochastically replace a subset of the predicted future centers with $\mathbf{c}_{\mathrm{prior}}$ through dropout. This regularization encourages the decoder to rely more on the visible context rather than center-position shortcuts. The coarse center loss is defined as
\begin{equation}
\mathcal{L}_{\mathrm{ctr}}^{coarse}
=
\operatorname{SmoothL1}(\hat{\mathbf{c}}^{\mathrm{coarse}},\mathbf{c}_{0}^{M}).
\label{eq:coarse_center_loss}
\end{equation}

\subsection{Micro-to-Macro Guided Latent Diffusion}

Unlike conventional deterministic reconstruction methods that directly predict a single masked representation, M2M-Diff4D learns a conditional velocity field over noise-perturbed masked-token states, enabling uncertainty-aware modeling of action evolution \cite{paper_ddpm}. Specifically, we define the teacher-encoded masked tokens $\mathbf{Z}_{M}^{T}$ as the clean target, i.e., $\mathbf{x}_{0}=\mathbf{Z}_{M}^{T}$. We then perturb $\mathbf{x}_{0}$ with Gaussian noise and parameterize the denoising direction through velocity prediction \cite{paper_vprediction}:
\begin{equation}
\mathbf{x}_{t}
=
\sqrt{\bar{\alpha}_{t}^{\mathrm{l}}}\mathbf{x}_{0}
+
\sqrt{1-\bar{\alpha}_{t}^{\mathrm{l}}}\boldsymbol{\epsilon}^{l}, \quad \mathbf{v}_{\mathrm{gt}}=\sqrt{\bar{\alpha}_{t}^{\mathrm{l}}}\boldsymbol{\epsilon}^{l}-
\sqrt{1-\bar{\alpha}_{t}^{\mathrm{l}}}\mathbf{x}_{0},
\label{eq:latent_forward}
\end{equation}
where $\mathbf{x}_{t}$ denotes the noisy masked tokens, $\bar{\alpha}_{t}^{\mathrm{l}}$ is the cumulative token-noise coefficient, $\boldsymbol{\epsilon}^{l}\sim\mathcal{N}(0,\mathbf{I})$ represents token-wise Gaussian noise, and $\mathbf{v}_{\mathrm{gt}}$ is the ground-truth velocity.

During denoising, the Velocity Denoiser constructs masked queries from $\mathbf{x}_{t}$, $\hat{\mathbf{c}}^{\mathrm{coarse}}$, and $\boldsymbol{\tau}^{M}$. These queries attend to the visible tokens and positions $(\mathbf{Z}_{V},\mathbf{P}_{V})$ through cross-attention, yielding the hidden features $\mathbf{h}_{m}$. An MLP then predicts the base velocity $\mathbf{v}_{\mathrm{base}}$, from which the coarse masked-token reconstruction is obtained as:
\begin{equation}
\label{eq:base_clean}
\mathbf{x}_{\mathrm{base}}
=
\sqrt{\bar{\alpha}_{t}^{\mathrm{l}}}\mathbf{x}_{t}-
\sqrt{1-\bar{\alpha}_{t}^{\mathrm{l}}}\mathbf{v}_{\mathrm{base}}.
\end{equation}

\textbf{Micro residual guidance}. Although the base reconstruction captures global dependencies from the visible context, it may remain insufficient for preserving fine-grained local geometry and motion continuity. We therefore introduce micro residual guidance to complement the base prediction by exploiting geometry-aware and motion-consistent visible neighbors \cite{paper_dgcnn}. Specifically, for each masked token $i$, the geometry-aware neighbors are first selected as:
\begin{equation}
d_{ij}^{g}
=
\left\|\hat{\mathbf{c}}^{\mathrm{coarse}}_{i}-\mathbf{c}_{j}^{V}\right\|_{2}^{2}
+
|\boldsymbol\tau_{i}^{M}-\boldsymbol\tau_{j}^{V}|,
\label{eq:micro_geo_distance}
\end{equation}
where $\mathbf{c}_{j}^{V}$ is a visible token center, and $\boldsymbol\tau_{j}^{V}$ denotes temporal indices. Next, motion-consistent neighbors are further selected by:
\begin{equation}
d_{ij}^{m}
=
\left\|\hat{\mathbf{c}}^{\mathrm{coarse}}_{i}-\mathbf{c}_{j}^{V}\right\|_{2}^{2}
+
\frac{|\Delta\boldsymbol\tau_{ij}-\Delta\boldsymbol\tau_{i}^{\star}|}{\Delta\boldsymbol\tau_{i}^{\star}+\omega_{t}}
-\cos(\mathbf{h}_{m,i},\mathbf{Z}_{V,j}),
\label{eq:micro_motion_distance}
\end{equation}
where $\Delta\boldsymbol{\tau}_{ij}=|\boldsymbol{\tau}_{i}^{M}-\boldsymbol{\tau}_{j}^{V}|$ is the temporal offset between masked token $i$ and visible token $j$, $\Delta\boldsymbol{\tau}_{i}^{\star}$ denotes the nearest temporal offset for token $i$, $\omega_{t}$ is a temporal stabilizer, and $\mathbf{Z}_{V,j}$ is the feature of the $j$-th visible token.

Subsequently, for each masked token $i$, its hidden feature $\mathbf{h}_{m,i}$ queries the nearest geometry-aware and motion-consistent neighbor sets through cross-attention, yielding the geometry context $\mathbf{o}_{i}^{g}$ and motion context $\mathbf{o}_{i}^{m}$, respectively. The token-wise micro residual velocity is predicted as:
\begin{equation}
\mathbf{v}_{\mathrm{micro},i}
=
\operatorname{MLP}
([\mathbf{h}_{m,i},\mathbf{o}_{i}^{g},\mathbf{o}_{i}^{m}]).
\label{eq:micro_velocity}
\end{equation}

\textbf{Macro residual guidance.} Beyond micro-level refinement, macro residual guidance further organizes masked tokens into semantic-structural slots, enabling denoising to capture dependencies among action components rather than treating tokens independently. Inspired by gravitational interactions, the $R$ slot centers initialized via FPS within the masked subclip serve as structural anchors that attract semantically related and spatially proximate masked tokens \cite{paper_slot_attention}.

For each masked token $i$, we construct a clustering feature $\mathbf{q}_{i}$ from $\mathbf{x}_{\mathrm{base},i}$, $\mathbf{h}_{m,i}$, and $\hat{\mathbf{c}}^{\mathrm{coarse}}_{i}$. The masked tokens are then iteratively grouped into $R$ slots through soft assignment:
\begin{equation}
A_{ir}
=\operatorname{Softmax}_{r}
\left(
\frac{\cos(\mathbf{q}_{i},\boldsymbol{\mu}_{r})}{\tau}-
\eta
\left\|
\hat{\mathbf{c}}^{\mathrm{coarse}}_{i}-
\mathbf{s}_{r}
\right\|_{2}^{2}
\right),
\label{eq:slot_assignment}
\end{equation}
where $A_{ir}$ denotes the assignment weight from token $i$ to slot $r$, $\tau$ is the assignment temperature, and $\eta$ is the spatial coefficient. At each assignment step, the slots are updated by aggregating masked tokens according to the assignment weights, where $\boldsymbol{\mu}_{r}$, $\mathbf{s}_{r}$, and $\mathbf{u}_{r}$ are computed from the clustering features, predicted coarse centers, and base reconstructions, respectively.

In addition, structural relations should be modeled not only within masked regions but also in alignment with the global visible context. Therefore, we independently organize the visible tokens into visible-slot prototypes. The masked tokens and masked slots then cross-attend to these prototypes to obtain $\mathbf{p}_{i}^{\mathrm{tok}}$ and $\mathbf{p}_{r}^{\mathrm{slot}}$, respectively. The resulting slot-level context $\mathbf{p}_{r}^{\mathrm{slot}}$ is subsequently assigned back to each masked token according to the assignment weights, yielding the token-wise context $\mathbf{p}_{i}$:
\begin{equation}
\mathbf{p}_{i}
=
\operatorname{LN}
\left(
\xi_{t}\mathbf{p}_{i}^{\mathrm{tok}}
+
(1-\xi_{t})\sum_{r}A_{ir}\mathbf{p}_{r}^{\mathrm{slot}}
\right),
\label{eq:prototype_fusion}
\end{equation}
where $\xi_{t}$ denotes the fusion coefficient. Subsequently, the masked slot representations are updated using the visible prototypes:
\begin{equation}
\tilde{\mathbf{u}}_{r}
=
\xi_{s}\mathbf{u}_{r}
+
(1-\xi_{s})\mathbf{p}_{r}^{\mathrm{slot}}.
\label{eq:visible_anchor}
\end{equation}

Accordingly, the binding loss between the masked tokens and their assigned slots is defined as:
\begin{equation}
\mathcal{L}_{\mathrm{bind}}
=\operatorname{Avg}
\left(
\frac{
\left\|
\hat{\mathbf{c}}^{\mathrm{coarse}}_{i}-
\bar{\mathbf{c}}_{i}
\right\|_{2}^{2}
}{{s_c^2}}
+
\left(
1-
\cos
\left(
\mathbf{x}_{\mathrm{base},i},
\bar{\mathbf{u}}_{i}
\right)
\right)\right),
\label{eq:binding_loss}
\end{equation}
where $\operatorname{Avg}(\cdot)$ denotes averaging over all masked tokens, $\bar{\mathbf{c}}_{i}=\sum_{r}A_{ir}\mathbf{s}_{r}$, $\bar{\mathbf{u}}_{i}=\sum_{r}A_{ir}\tilde{\mathbf{u}}_{r}$, and ${s_c}$ is a spatial scale factor.

However, the attraction mechanism may inadvertently bring semantically unrelated slots closer. We therefore introduce a Roche-limit-inspired separation constraint to preserve relative margins between semantically dissimilar slots. Specifically, we first estimate the radius of each slot as:
\begin{equation}
\rho_{r}
=
\sqrt{
\frac{
\sum_{i}A_{ir}\left\|\mathbf{s}_{r}-\hat{\mathbf{c}}^{\mathrm{coarse}}_{i}\right\|_{2}^{2}
}{
\sum_{i}A_{ir} + \varepsilon_{\mathrm{stab}}
}
},
\label{eq:slot_radius}
\end{equation}
where $\varepsilon_{\mathrm{stab}}$ is a positive constant introduced for stability. The Roche-style separation margin between slots $r$ and $l$ is then computed as:
\begin{equation}
m_{rl}
=
(\rho_{r}+\rho_{l})
[
\gamma_{c}a_{rl}
+
\gamma_{f}(1-a_{rl})
],
\label{eq:roche_expected}
\end{equation}
where $a_{rl}$ is the normalized semantic affinity between slots $r$ and $l$, and $\gamma_{c}$ and $\gamma_{f}$ are weighting coefficients. The Roche-style separation loss is defined as:
\begin{equation}
\mathcal{L}_{\mathrm{roche}}
=
\frac{
\sum_{r\neq l}
\mathcal{R}_{rl}[m_{rl}-d_{rl}]_{+}^{2}
}{
\sum_{r\neq l}\mathcal{R}_{rl}+\varepsilon_{\mathrm{stab}}
},
\label{eq:roche_loss}
\end{equation}
where
$d_{rl}
=
\left\|
\mathbf{s}_{r}-\mathbf{s}_{l}
\right\|_{2}$, $\mathcal{R}_{rl}=(1-a_{rl})
\sigma((m_{rl}-d_{rl})/\tau_d)$, $\sigma(\cdot)$ denotes the sigmoid function, and $\tau_d$ is a distance temperature.

Although the slot-level Roche-style constraint maintains separation between semantically unrelated slots, masked tokens near slot boundaries may still be attracted by neighboring slots. We therefore further extend the Roche-style constraint to individual masked tokens:
\begin{equation}
\label{eq:token_roche_context}
\begin{aligned}
B_{il}
&=
\sum_{k=1}^{R}A_{ik}\mathcal{R}_{kl},
&
\mathbf{r}_{i}
&=
\sum_{l=1}^{R}B_{il}\tilde{\mathbf{u}}_{l},
\end{aligned}
\end{equation}
where $B_{il}$ denotes the propagated token-level separation weight between masked token $i$ and slot $l$, and $\mathbf{r}_{i}$ represents the separation-aware context of token $i$. Finally, the token-wise macro residual velocity is predicted as:
\begin{equation}
\mathbf{v}_{\mathrm{macro},i}
=
\operatorname{MLP}
([\mathbf{h}_{m,i},\mathbf{x}_{\mathrm{base},i},\mathbf{p}_{i},\mathbf{r}_{i}]).
\label{eq:macro_velocity}
\end{equation}

\begin{table*}[t]
\caption{Action recognition accuracy on MSRAction-3D \cite{paper_msr}.}
\label{tab:tabmsr3d}
\centering
\addtolength{\tabcolsep}{17pt}

\begin{tabular}{llcc}
\toprule
& Method & Reference & Accuracy (\%) \\
\midrule

\multirow{6}{*}{\shortstack{Supervised\\Learning}}
& P4Transformer \cite{paper_p4transformer}
& CVPR 2021 & 90.94 \\

& PST-Transformer \cite{paper_pst-transformer}
& TPAMI 2022 & 93.73 \\

& 3DInAction \cite{paper_3dinaction}
& CVPR 2024 & 92.23 \\

& Mamba4D \cite{paper_mamba4d}
& CVPR 2025 & 93.38 \\

& PL2-Transformer \cite{paper_pl2_transformer}
& ACM MM 2025 & 94.08 \\

& PvNeXt \cite{paper_pvnext}
& ICLR 2025 & 94.77 \\

\midrule

\multirow{7}{*}{\shortstack{End-to-end\\Fine-tuning}}
& P4Transformer + MaST-Pre \cite{paper_mastpre}
& ICCV 2023 & 91.29 \\

& P4Transformer + M2PSC \cite{paper_m2psc}
& ECCV 2024 & 93.03 \\

& \multicolumn{1}{
    >{\columncolor{cyan!12}[0pt][\tabcolsep]}l
  }{\textbf{P4Transformer + M2M-Diff4D}}
& \cellcolor{cyan!12}Ours
& \cellcolor{cyan!12}\textbf{94.59} \\

& PST-Transformer + 4DMAP \cite{paper_4dmap_pointnet4d}
& WACV 2026 & 94.76 \\

& PST-Transformer + DeSPITE \cite{paper_DeSPITE}
& ICCV 2025 & 95.47 \\

& PST-Transformer + DiMP \cite{paper_dimp}
& arXiv 2026 & 95.51 \\

& \multicolumn{1}{
    >{\columncolor{cyan!12}[0pt][\tabcolsep]}l
  }{\textbf{PST-Transformer + M2M-Diff4D}}
& \cellcolor{cyan!12}Ours
& \cellcolor{cyan!12}\textbf{95.67} \\

\bottomrule
\end{tabular}
\end{table*}

\textbf{Micro-to-Macro Guided Prediction}. The final velocity prediction is obtained by integrating the base velocity $\mathbf{v}_{\mathrm{base}}$ with micro and macro residual guidance:
\begin{equation}
\mathbf{v}_{\mathrm{pred}}
=
\mathbf{v}_{\mathrm{base}}
+
g_{\mu}\mathbf{v}_{\mathrm{micro}}
+
g_{m}\mathbf{v}_{\mathrm{macro}},
\label{eq:final_velocity}
\end{equation}
where $g_{\mu}$ and $g_{m}$ denote noise-dependent coefficients. Notably, the final velocity loss does not directly supervise the micro and macro residuals. We therefore define the residual target as $\mathbf{r}_{\mathrm{vel}}=\mathbf{v}_{\mathrm{gt}}-\mathbf{v}_{\mathrm{base}}$ and formulate the corresponding residual losses as:
\begin{equation}
\mathcal{L}_{\mu}
=
\left\|\mathbf{v}_{\mathrm{micro}}-\omega_{\mu}\mathbf{r}_{\mathrm{vel}}\right\|_{2}^{2},
\quad
\mathcal{L}_{m}
=
\left\|\mathbf{v}_{\mathrm{macro}}-\omega_{m}\mathbf{r}_{\mathrm{vel}}\right\|_{2}^{2},
\label{eq:residual_losses}
\end{equation}
where $\omega_{\mu}$ and $\omega_{m}$ denote the weighting coefficients for the micro and macro residual losses, respectively. The total diffusion loss is defined as:
\begin{equation}
\mathcal{L}_{\mathrm{diff}}
=
\left\|\mathbf{v}_{\mathrm{pred}}-\mathbf{v}_{\mathrm{gt}}\right\|_{2}^{2}
+\lambda
(
\mathcal{L}_{\mathrm{bind}}
+
\mathcal{L}_{\mathrm{roche}}
+
\mathcal{L}_{\mu}
+
\mathcal{L}_{m}
),
\label{eq:diffusion_loss}
\end{equation}
where $\lambda$ denotes the loss weighting coefficient.

\subsection{Overall Training Objective}
Given the final predicted velocity $\mathbf{v}_{\mathrm{pred}}$, the masked-token prediction $\mathbf{x}_{\mathrm{pred}}$ is recovered following Eq.~(\ref{eq:base_clean}). To improve geometric reconstruction, we further predict a coordinate residual to refine the coarse positions:
\begin{equation}
\Delta \mathbf{c}_{i}^{M}
=\tanh
\left(
\operatorname{MLP}
\left(
[
\mathbf{x}_{\mathrm{pred},i},
\phi(\hat{\mathbf{c}}^{\mathrm{coarse}}_{i}),
\bar{\mathbf{x}}_{\mathrm{pred}}
]
\right)
\right),
\label{eq:center_refine_residual}
\end{equation}
where $\phi$ denotes the positional embedding, and $\bar{\mathbf{x}}_{\mathrm{pred}}=\operatorname{Avg}(\mathbf{x}_{\mathrm{pred}})$. The final center loss is defined as:
\begin{equation}
\mathcal{L}_{\mathrm{ctr}}
=\mathcal{L}_{\mathrm{ctr}}^{coarse} +
\operatorname{SmoothL1}(\hat{\mathbf{c}}^{\mathrm{coarse}}+\Delta \mathbf{c}^{M},\mathbf{c}_{0}^{M}).
\label{eq:center_loss}
\end{equation}

In addition, to preserve semantic consistency throughout diffusion denoising, we impose token-wise and global semantic InfoNCE losses \cite{paper_crossnet} on $\mathbf{x}_{\mathrm{pred}}$, yielding $\mathcal{L}_{\mathrm{token}}$ and $\mathcal{L}_{\mathrm{global}}$, respectively. The overall pretraining objective is formulated as the weighted sum of all loss terms:
\begin{equation}
\mathcal{L}
=\mathcal{L}_{\mathrm{diff}} + \lambda_{c}\mathcal{L}_{\mathrm{ctr}}+ \lambda_{t}\mathcal{L}_{\mathrm{token}} + \lambda_{g}\mathcal{L}_{\mathrm{global}},
\label{eq:total_loss}
\end{equation}
where $\lambda_{c}$, $\lambda_{t}$, and $\lambda_{g}$ denote the corresponding weighting coefficients.

\begin{table*}[htbp]
\caption{4D Action Understanding results on CRAFT-4D.}
\label{tab:tabcraft4d}
\centering
\addtolength{\tabcolsep}{8pt}
\begin{tabular}{ll|c|ccc}
\toprule
 & Method & Reference & OA $\uparrow$ & PIA $\uparrow$ & PCR $\downarrow$ \\ 
\midrule

\multirow{4}{*}{\shortstack{Supervised\\Learning}}
& PSTNet \cite{paper_pstnet} & ICLR 2021 & 70.34 & 92.18 & 23.69 \\
& P4Transformer \cite{paper_p4transformer} & CVPR 2021 & 78.44 & 94.37 & 16.87 \\
& PST-Transformer \cite{paper_pst-transformer} & TPAMI 2022 & 67.94 & 94.22 & 27.90 \\
& PL2-Transformer \cite{paper_pl2_transformer} & ACM MM 2025 & 70.90 & 95.49 & 25.75 \\ 

\midrule

\multirow{6}{*}{\shortstack{End-to-end\\Fine-tuning}}
& P4Transformer + PointCMP \cite{paper_pointcmp} & CVPR 2023 & 68.56 & 87.51 & 21.65 \\
& P4Transformer + MaST-Pre \cite{paper_mastpre} & ICCV 2023 & 73.43 & 92.49 & 20.60 \\

& \multicolumn{1}{>{\columncolor{cyan!12}[0pt][\tabcolsep]}l|}{\textbf{P4Transformer + M2M-Diff4D}}
& \cellcolor{cyan!12}Ours
& \cellcolor{cyan!12}\textbf{80.67}
& \cellcolor{cyan!12}\textbf{94.83}
& \cellcolor{cyan!12}\textbf{14.93} \\

& PST-Transformer + PointCMP \cite{paper_pointcmp} & CVPR 2023 & 66.05 & 92.73 & 28.77 \\
& PST-Transformer + MaST-Pre \cite{paper_mastpre} & ICCV 2023 & 76.85 & 94.25 & 18.47 \\

& \multicolumn{1}{>{\columncolor{cyan!12}[0pt][\tabcolsep]}l|}{\textbf{PST-Transformer + M2M-Diff4D}}
& \cellcolor{cyan!12}Ours
& \cellcolor{cyan!12}\textbf{79.98}
& \cellcolor{cyan!12}\textbf{95.07}
& \cellcolor{cyan!12}\textbf{15.87} \\ 

\bottomrule
\end{tabular}
\end{table*}

\begin{figure*}[htbp]
\centering  
\includegraphics[width=0.78\textwidth]{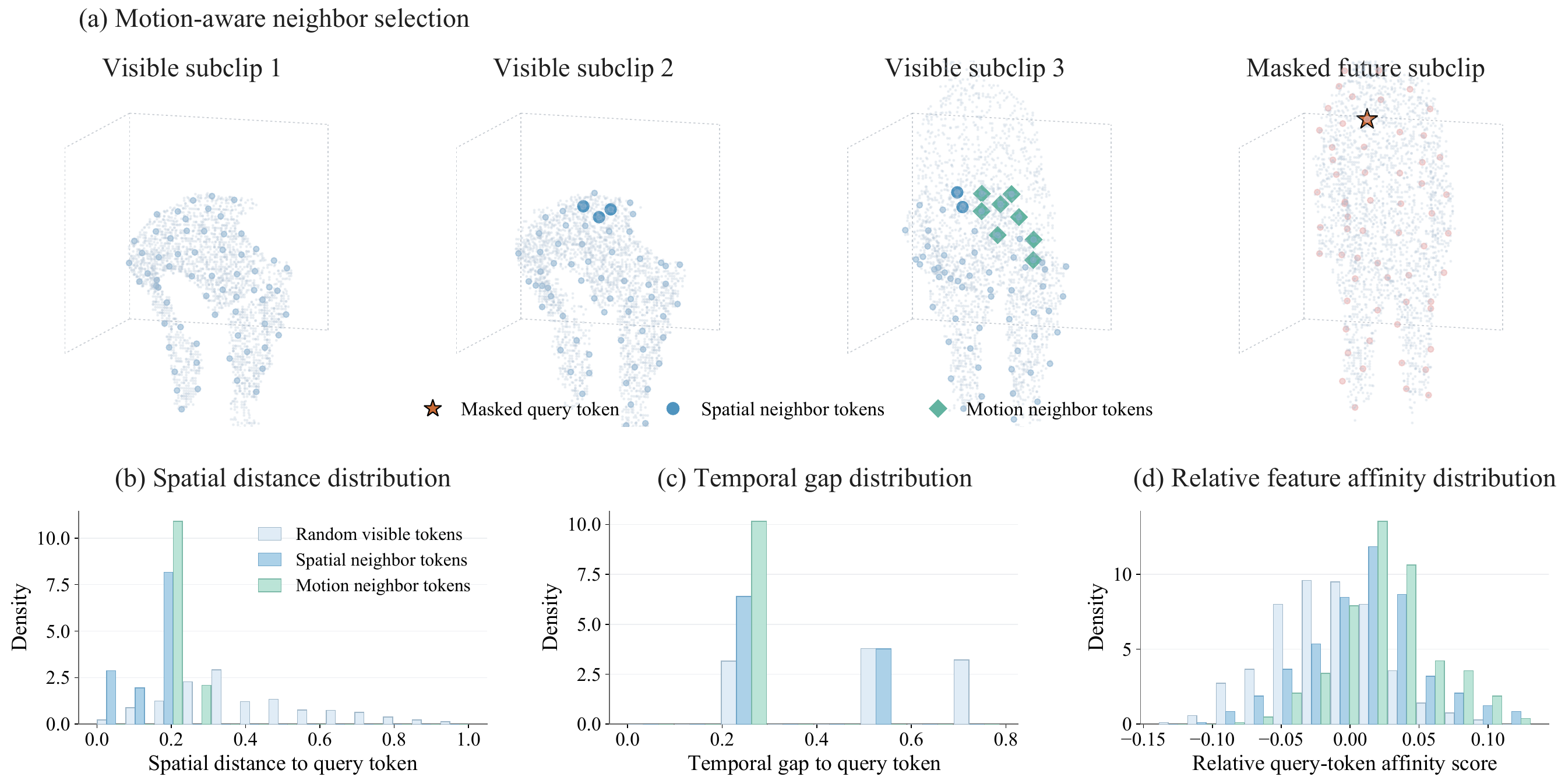} % Reduce the figure size so that it is slightly narrower than the column. Don't use precise values for figure width.This setup will avoid overfull boxes.
\caption{Visualization of micro velocity guidance via geometry-aware and motion-consistent neighbor selection. (a) shows the masked query token and its selected geometry-aware and motion-consistent neighbors from visible subclips. (b)--(d) compare the spatial distance, temporal gap, and relative feature-affinity score distributions of random visible tokens, geometry-aware neighbors, and motion-consistent neighbors.}
\label{fig:micro_behavior}
\end{figure*}

\section{EXPERIMENTS}
We first present the implementation details and compare M2M-Diff4D with representative supervised and self-supervised methods on MSRAction-3D, CRAFT-4D, and HOI4D. We then conduct ablation studies to evaluate its key architectural designs.

\subsection{Implementation Details}
\label{sec:Details}
Following the standard protocols in \cite{paper_pointcmp,paper_dimp}, we compare M2M-Diff4D with state-of-the-art methods on MSRAction-3D \cite{paper_msr} and HOI4D \cite{paper_hoi4d}, and further evaluate evolution-aware 4D understanding on CRAFT-4D. During pretraining, we use 24-frame sequences with 1,024 points per frame and train the model for 200 epochs. During fine-tuning, we sample 2,048 points per frame and optimize the pretrained model for 50 epochs. All experiments are conducted on six NVIDIA Tesla V100 GPUs.

\begin{table*}[t]
\caption{4D action segmentation results on HOI4D \cite{paper_hoi4d}.}
\label{tab:tabhoi4d}
\centering
\addtolength{\tabcolsep}{10pt}
\begin{tabular}{l|c|c|c|c|c|c}
\toprule
Method & Reference & Acc. & Edit & F1@10 & F1@25 & F1@50 \\ 
\midrule
P4Transformer \cite{paper_p4transformer} & CVPR 2021 & 71.2 & 73.1 & 73.8  & 69.2  & 58.2  \\
\rowcolor{groupblue}
PPTr \cite{paper_pptr} & ECCV 2022 & 77.4 & 80.1 & 81.7  & 78.5  & 69.5  \\
PointNet4D++ \cite{paper_4dmap_pointnet4d} & WACV 2026 & 78.5 & 80.7 & 81.6  & 78.7  & 69.6  \\
PvNeXt \cite{paper_pvnext} & ICLR 2025 & 78.5 & 84.5 & 85.6  & 82.4  & 73.0  \\
Mamba4D \cite{paper_mamba4d} & CVPR 2025 & 85.5 & 91.3 & 92.6  & 91.2  & 85.5  \\ 
\midrule
PPTr + VideoMAE \cite{paper_videomae} & NeurIPS 2022 & 78.6 & 80.2 & 81.9  & 78.7  & 69.9  \\
PPTr + C2P \cite{paper_c2p} & CVPR 2023 & 81.1 & 84.0 & 85.4  & 82.5  & 74.1  \\
4DMAP++ \cite{paper_4dmap_pointnet4d} & WACV 2026 & 81.5 & 84.5 & 85.6  & 82.5  & 74.5  \\
PPTr + DiMP \cite{paper_dimp} & arXiv 2026 & 83.9 & 86.1 & 89.1  & \textbf{86.6}  & 81.4  \\
\rowcolor{cyan!12}
\textbf{PPTr + M2M-Diff4D} & Ours & \textbf{84.5} & \textbf{86.3} & \textbf{90.2}  & 86.5  & \textbf{82.3}  \\
\bottomrule
\end{tabular}
\end{table*}

\subsection{Downstream Experiments}

\subsubsection{3D Action Recognition on MSRAction-3D}
\begin{figure}[htbp]
\centering
\includegraphics[width=0.90\columnwidth]{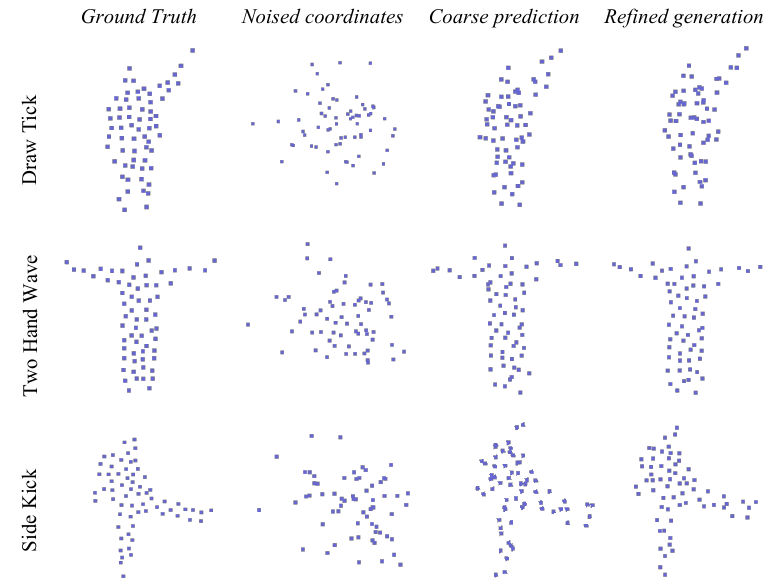} % Reduce the figure size so that it is slightly narrower than the column. Don't use precise values for figure width.This setup will avoid overfull boxes.
\caption{Visualization of masked-coordinate recovery on MSRAction-3D. The refined generation better preserves body structure than the coarse prediction.}
\label{fig:reconvisual}
\end{figure}

As reported in Table \ref{tab:tabmsr3d}, M2M-Diff4D substantially improves the scratch-trained baselines and outperforms methods using deterministic reconstruction targets. The larger gains on P4Transformer \cite{paper_p4transformer} than on PST-Transformer \cite{paper_pst-transformer} suggest that the richer attention interactions of PST-Transformer may already capture part of the geometric and motion information acquired through pretraining. To further analyze micro residual velocity guidance, Fig.~\ref{fig:micro_behavior} visualizes the geometry-aware and motion-consistent neighbor selections. Geometry-aware selection relies primarily on spatial proximity and may retrieve nearby tokens from less relevant temporal phases. In contrast, motion-consistent selection additionally incorporates temporal offset and feature affinity, yielding neighbors that are spatially proximate, phase-related, and feature-consistent with the masked query token. Fig.~\ref{fig:reconvisual} further illustrates the two-stage masked-token coordinate reconstruction of M2M-Diff4D on MSRAction-3D.

\begin{table*}[htbp]
\caption{Component ablation of M2M-Diff4D on CRAFT-4D and HOI4D \cite{paper_hoi4d}. 
`Cond. Diffusion' denotes conditional latent diffusion, and `Noisy Pos. Prediction' denotes the Spatio-temporal Center Modeling.}
\label{tab:main_ablation}
\centering
\addtolength{\tabcolsep}{4pt}
\begin{tabular}{cccccccccc}
\toprule
\multirow{2}{*}{\begin{tabular}[c]{@{}c@{}}Cond.\\ Diffusion\end{tabular}} &
  \multirow{2}{*}{\begin{tabular}[c]{@{}c@{}}Micro\\ Guidance\end{tabular}} &
  \multirow{2}{*}{\begin{tabular}[c]{@{}c@{}}Macro\\ Guidance\end{tabular}} &
  \multirow{2}{*}{\begin{tabular}[c]{@{}c@{}}Noisy Pos.\\ Prediction\end{tabular}} &
  \multirow{2}{*}{\begin{tabular}[c]{@{}c@{}}Teacher\\ Encoder\end{tabular}} &
  \multicolumn{2}{c}{CRAFT-4D} &
   &
  \multicolumn{2}{c}{HOI4D} \\ \cline{6-7} \cline{9-10} 
 &
   &
   &
   &
   &
  OA $\uparrow$ &
  PIA $\uparrow$ &
   &
  F1@50 $\uparrow$ &
  Acc. $\uparrow$ \\ \midrule
$\usym{2713}$ &
   &
   &
   &
   &
  75.12 &
  93.61 &
   &
  75.60 &
  81.43 \\
$\usym{2713}$ &
  $\usym{2713}$ &
   &
   &
   &
  76.84 &
  94.16 &
   &
  78.32 &
  82.47 \\
$\usym{2713}$ &
   &
  $\usym{2713}$ &
   &
   &
  77.21 &
  94.37 &
   &
  78.86 &
  82.68 \\
$\usym{2713}$ &
  $\usym{2713}$ &
  $\usym{2713}$ &
   &
   &
  78.40 &
  94.72 &
   &
  80.44 &
  83.56 \\
$\usym{2713}$ &
  $\usym{2713}$ &
  $\usym{2713}$ &
  $\usym{2713}$ &
   &
  79.22 &
  94.90 &
   &
  81.42 &
  84.08 \\
  \rowcolor{cyan!12}
$\usym{2713}$ &
  $\usym{2713}$ &
  $\usym{2713}$ &
  $\usym{2713}$ &
  $\usym{2713}$ &
  \textbf{79.98} &
  \textbf{95.07} &
  \multicolumn{1}{l}{} &
  \textbf{82.33} &
  \textbf{84.54} \\ \bottomrule
\end{tabular}
\end{table*}

\subsubsection{4D Action Understanding on CRAFT-4D}
Unlike conventional datasets, actions in CRAFT-4D often share similar poses and geometric structures, placing greater emphasis on temporal evolution for discrimination. We therefore adopt clip-level evaluation to avoid the temporal smoothing introduced by multi-clip voting. As shown in Table \ref{tab:tabcraft4d}, most models achieve higher PIA than OA, indicating that they can recognize coarse action groups but remain limited in distinguishing temporal direction and state transitions. Among the supervised baselines, P4Transformer achieves the highest OA and the lowest PCR, benefiting from explicit positional embeddings and global self-attention for modeling cross-temporal token relations. In contrast, the strong PST-Transformer emphasizes spatial geometry through spatial-displacement attention, which may lead to an over-reliance on local geometric similarity and weaker performance on CRAFT-4D.

For self-supervised methods, PointCMP underperforms its supervised counterpart, suggesting that similarity-guided reconstruction and global semantic contrast may suppress subtle temporal differences. MaST-Pre captures phase continuity and action-state transitions through deterministic multi-spatio-temporal masking, but may still average over plausible temporal evolutions. Although it improves PST-Transformer, its performance remains below that of the supervised P4Transformer baseline. In contrast, M2M-Diff4D achieves the best results on both backbones, particularly increasing the OA of PST-Transformer from 67.94\% to 79.98\%. These results indicate that pretraining for truly 4D data should move beyond geometric structure modeling toward explicit learning of spatio-temporal evolution.

\subsubsection{4D Action Segmentation on HOI4D}
Unlike 3D action recognition, HOI4D \cite{paper_hoi4d} focuses on fine-grained action segmentation, which requires temporally consistent action understanding and accurate boundary prediction. As shown in Table \ref{tab:tabhoi4d}, M2M-Diff4D outperforms previous pretraining methods, with particularly notable gains in F1 scores. These results suggest that probabilistic motion targets are more effective than deterministic targets for modeling the evolution of human-object interactions. Intuitively, micro-to-macro residual guidance further improves fine-grained segmentation by preserving local motion patterns and strengthening global structural relations in human-object interactions.

\begin{table}[htbp]
\caption{Ablation study of micro-to-macro guidance designs on CRAFT-4D.
OA and PIA denote overall accuracy and pair-invariant accuracy, respectively.}
\label{tab:micro_macro_strategy}
\centering
\addtolength{\tabcolsep}{0.5pt}

\begin{tabular}{clcc}
\toprule
\multicolumn{1}{l}{}
& \multicolumn{1}{c}{Strategy}
& OA $\uparrow$
& PIA $\uparrow$ \\
\midrule

\multirow{4}{*}{\begin{tabular}[c]{@{}c@{}}Micro\\ Guidance\end{tabular}}
& w/o Geometry Neighbors
& 79.18
& 94.82 \\

& w/o Motion Neighbors
& 78.76
& 94.59 \\

& Fixed Temporal Offset
& 78.46
& 94.54 \\

& \multicolumn{1}{
    >{\columncolor{cyan!12}[0pt][\tabcolsep]}l
  }{Default setting (Ours)}
& \cellcolor{cyan!12}\textbf{79.98}
& \cellcolor{cyan!12}\textbf{95.07} \\

\midrule

\multirow{4}{*}{\begin{tabular}[c]{@{}c@{}}Macro\\ Guidance\end{tabular}}
& w/o Visible Prototypes
& 78.64
& 94.48 \\

& Visible Global Pooling
& 78.72
& 94.63 \\

& w/o Roche-style Separation
& 79.37
& 94.92 \\

& \multicolumn{1}{
    >{\columncolor{cyan!12}[0pt][\tabcolsep]}l
  }{Default setting (Ours)}
& \cellcolor{cyan!12}\textbf{79.98}
& \cellcolor{cyan!12}\textbf{95.07} \\

\bottomrule
\end{tabular}
\end{table}

\subsection{Ablation Studies}

\subsubsection{Progressive Component Analysis}
Table \ref{tab:main_ablation} reports progressive ablations with PST-Transformer \cite{paper_pst-transformer} on CRAFT-4D and PPTr \cite{paper_pptr} on HOI4D \cite{paper_hoi4d}. Conditional latent diffusion introduces a distributional target, but base reconstruction alone provides limited constraints on fine-grained geometry and local motion continuity. Both micro and macro residual guidance yield consistent gains, highlighting the importance of local neighborhood modeling and slot-level structural organization. Shortcut-resistant position prediction and the teacher encoder further improve diffusion learning.

\subsubsection{Effect of Micro-to-Macro Guidance Design}
Table \ref{tab:micro_macro_strategy} ablates the internal designs of micro-to-macro guidance. For micro guidance, removing motion-consistent neighbors causes a larger performance drop than removing geometry-aware neighbors, showing that motion-consistent visible tokens are more informative than spatial proximity alone. Fixing the temporal offset further degrades performance, indicating that temporal offsets should adapt to action dynamics. For macro guidance, visible prototypes outperform global pooling, highlighting the importance of structured visible anchors for slot binding. Removing Roche-style separation reduces inter-slot margins and structural diversity.

\begin{figure}[htbp]
\centering
\includegraphics[width=0.48\textwidth]{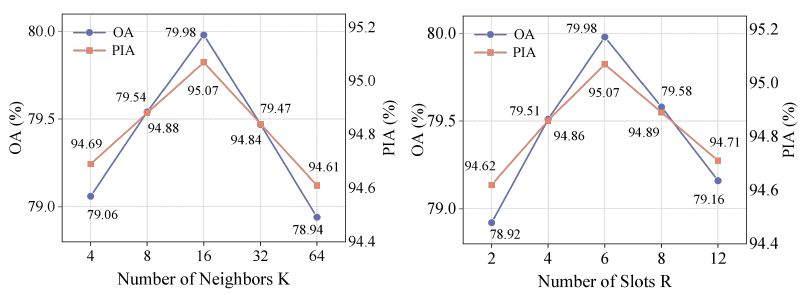} 
\caption{Accuracy trends of neighbor size and slot number on CRAFT-4D. Both OA and PIA achieve the best performance when Neighbors $K=16$ and Slots $R=6$, indicating that moderate local neighbors and semantic-structural slots provide a better balance for micro-to-macro guidance.}
\label{fig:neighbor_slot}
\end{figure}

\subsubsection{Neighborhood and Slot Configuration}
Fig.~\ref{fig:neighbor_slot} analyzes the influence of neighborhood size and slot number on the performance of M2M-Diff4D. As Neighbors $K$ increases from 4 to 16, both OA and PIA progressively improve, suggesting that sufficient local neighbors are needed for motion-aware feature mining, whereas larger $K$ may introduce semantically irrelevant visible tokens. In addition, the model performs best when the slot number is set to 6, since too few slots fail to sufficiently represent action parts, while too many slots over-fragment structural patterns.

\subsection{Challenge-wise Diagnostic Analysis on CRAFT-4D}
\begin{figure}[htbp]
\centering
\includegraphics[width=0.47\textwidth]{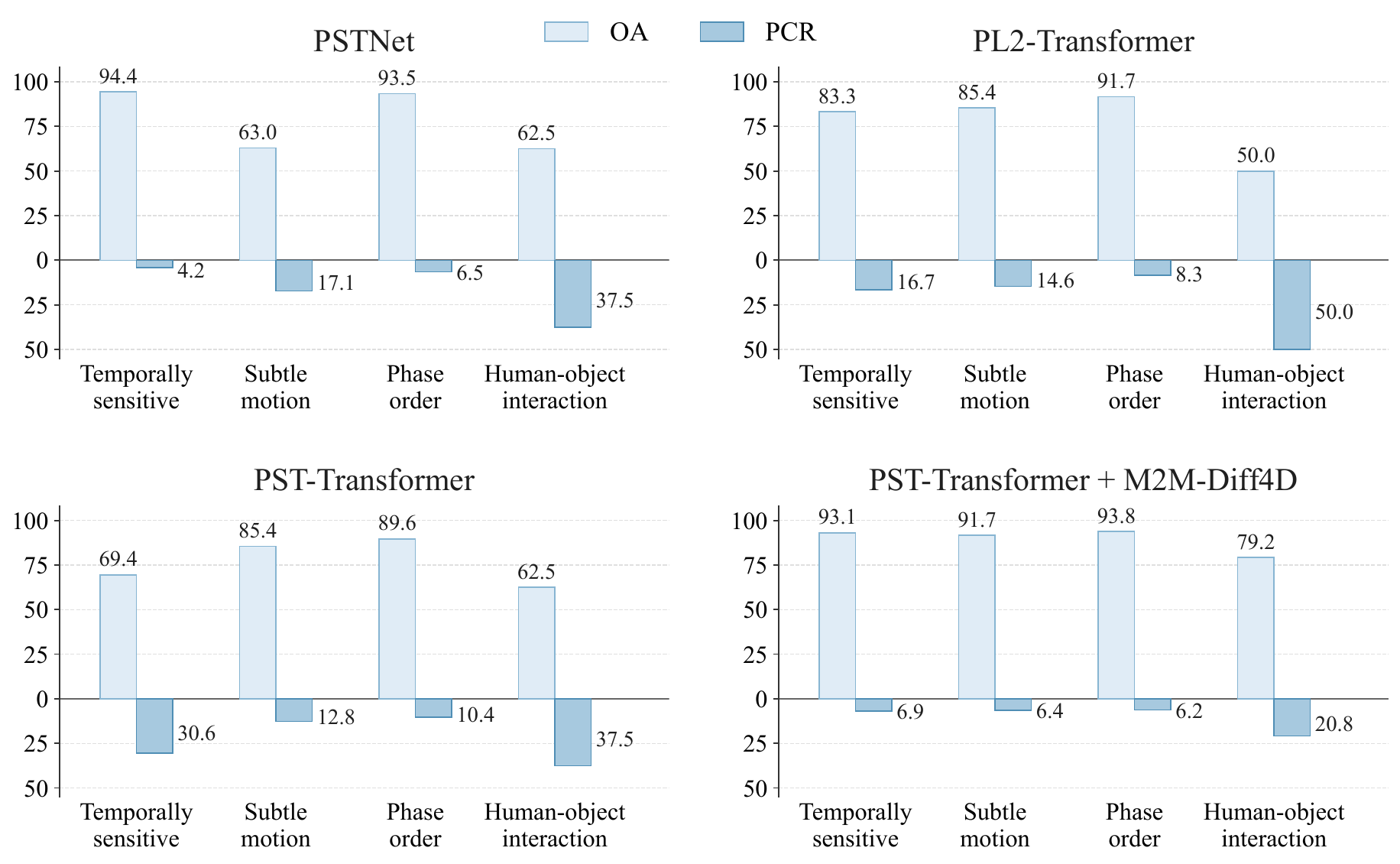} 
\caption{Challenge-wise video results on CRAFT-4D. OA and PCR of representative models are reported across four challenge groups. The results reveal distinct model biases across different 4D challenges and show that M2M-Diff4D pretraining leads to more balanced downstream performance.}
\label{fig:challenge_video_results}
\end{figure}

We further report video-level OA and PCR across the four challenge groups to evaluate the diagnostic capability of CRAFT-4D (Fig.~\ref{fig:challenge_video_results}). PSTNet, which explicitly models temporal information, performs well on simple temporally sensitive cases, but its performance degrades on subtle-motion cases requiring fine-grained geometric discrimination. In contrast, PST-Transformer benefits from spatio-temporal coordinate modeling and captures subtle local variations more effectively, yet remains vulnerable to temporal chirality and evolving human-object relations. Overall, CRAFT-4D exposes the challenge-specific representational limitations of current 4D models.

\section{Discussion and Conclusion}
In this paper, we rethink truly dynamic 4D point cloud understanding by proposing CRAFT-4D and M2M-Diff4D. CRAFT-4D provides an evolution-aware benchmark that evaluates temporal direction, phase order, subtle local geometry, and evolving human-object relations. M2M-Diff4D introduces micro-to-macro guided diffusion pretraining to preserve local motion patterns and model global structural relations during denoising. Experiments demonstrate that M2M-Diff4D achieves superior performance across 3D action recognition, 4D action understanding, and 4D action segmentation. However, CRAFT-4D remains limited in scale, diversity, and multimodal coverage. Future work will extend CRAFT-4D to cover broader open-world 4D scenarios and explore vision-language-guided 4D understanding. To facilitate community use, CRAFT-4D will be standardized and publicly released with privacy safeguards.

\bibliographystyle{IEEEtran}
\bibliography{mybib}

\end{document}